\documentclass[letterpaper]{article} 
\usepackage[preprint]{aaai2027}  
\usepackage[hyphens]{url}  
\usepackage{graphicx} 
\usepackage{natbib}  
\usepackage{caption} 
\usepackage{booktabs}
\usepackage{amsfonts}
\usepackage{amsmath}
\usepackage{amssymb}
\usepackage{multirow}
\usepackage{array}
\title{ReGMI: Refreshable Gradient-Matched Distilled Images for Class-Incremental Learning}

\author{De Cheng\textsuperscript{1}, Yancheng Li\textsuperscript{1}, Lingfeng He\textsuperscript{1}, Zhipeng Xu\textsuperscript{1},\\
Xinyang Jiang\textsuperscript{2}, Nannan Wang\textsuperscript{1}}
\affiliations{\textsuperscript{1}Xidian University\\
\textsuperscript{2}Microsoft}

\newcommand{\old}{\mathrm{old}}
\newcommand{\new}{\mathrm{new}}

\begin{document}

\maketitle
\thispagestyle{plain}
\pagestyle{plain}

\begin{abstract}
Class-incremental learning (CIL) requires acquiring new classes while retaining old knowledge. Real-image replay consumes substantial memory, whereas compact prototypes or historical gradients discard information useful for backbone adaptation. We propose ReGMI, a continual data distillation and gradient coordination framework that retains one trainable synthetic image per class. Continual Data Distillation (CDD) matches new-task classifier gradients to those induced by real images and refreshes historical images via cross-backbone gradient and feature matching. Gradient Coordination (GC) treats the gradients induced by the distilled memory as old-task proxies and combines a Pareto-guided preservation direction with the current gradient in the LoRA subspace. The refreshed memory also supports classifier retraining. Experiments on ImageNet-R, ImageNet-A, CUB-200, and CIFAR-100 demonstrate competitive or leading performance across task granularities with a compact replay memory. On ImageNet-R, ReGMI improves both final and average accuracy across 5-, 10-, and 20-task protocols while retaining a replay payload of 30.11 MB for all 200 classes.

\end{abstract}

\section{Introduction}
Class-incremental learning (CIL) continually acquires new categories from sequential data \citep{thrun1995lifelong,rebuffi2017icarl}. Standard training suffers from catastrophic forgetting \citep{mccloskey1989catastrophic,kirkpatrick2017ewc}, as new-task updates overwrite old knowledge. Pre-trained models (PTMs) offer transferable representations and parameter-efficient adaptation. Updating only a small number of trainable parameters allows efficient adaptation while retaining much of the generalization of the pre-trained backbone. Yet without access to historical data, continual adaptation can still cause interference between old and new tasks, leading to the stability--plasticity dilemma.

\begin{figure}[!t]
    \centering
    \includegraphics[width=0.92\columnwidth]{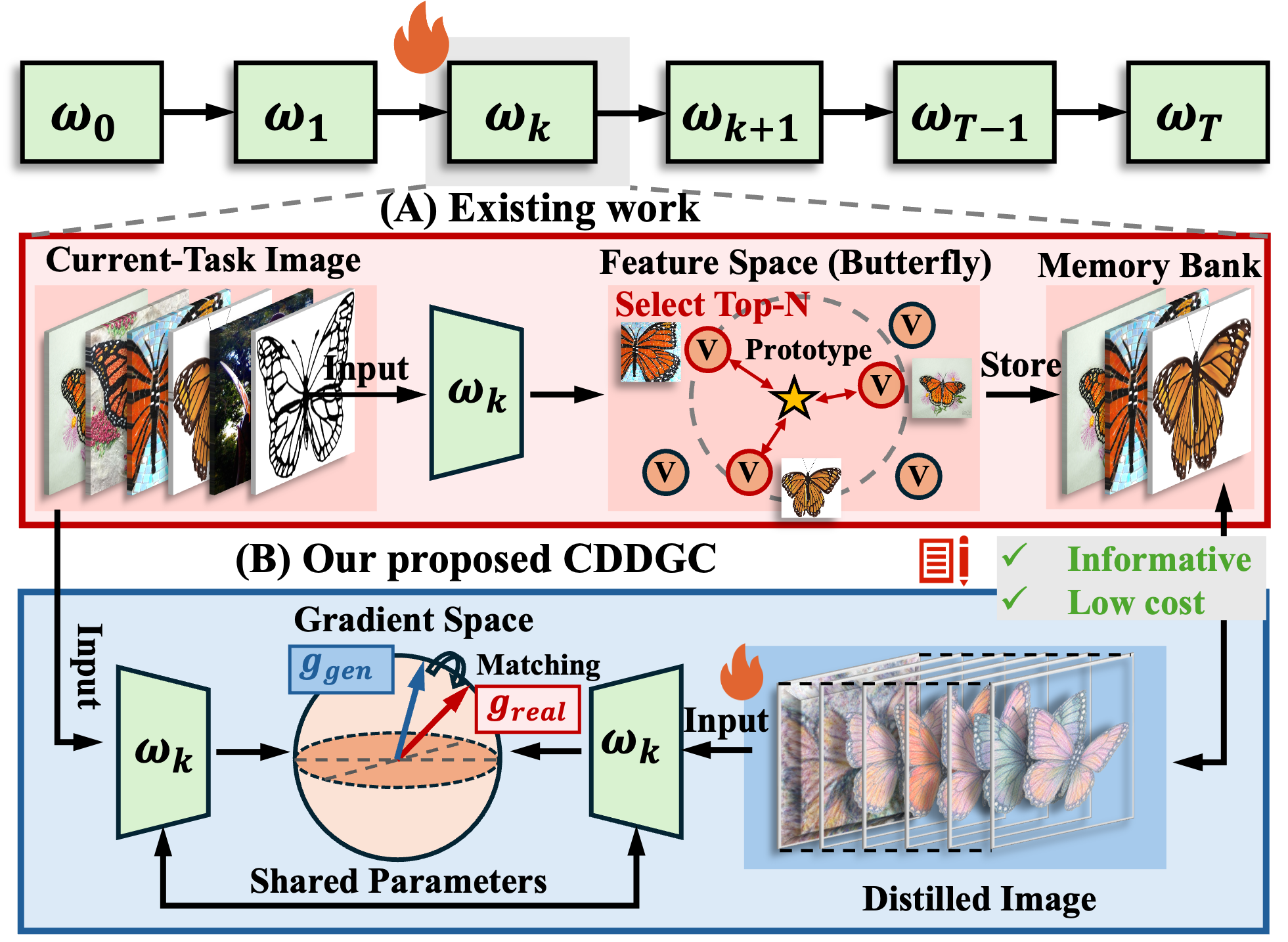}
    \caption{Comparison between distillation and other replay-based methods.}
    \label{fig:intro}
\end{figure}

Replay methods retain old examples and jointly rehearse them with current-task data to mitigate forgetting \citep{rebuffi2017icarl,buzzega2020dark,bang2021rainbow,tiwari2022gcr}, but require sizable memory buffers. More compact alternatives store class prototypes or distributions \citep{goswami2023fecam,li2024fcs,rypesc2024trb}, or use historical gradient information to constrain new-task updates \citep{liang2024inflora,he2026loda,liu2025loradrs}. Such summaries can discard image-level evidence useful for backbone adaptation (Figure~\ref{fig:intro}). We ask: \emph{How can we retain rich image-level training signals under a minimal storage budget?}

\subsection{Motivation and Contributions}
This motivates us to distill the original task data into a compact set of synthetic images tailored to the backbone. Our key insight is that PTMs provide rich and transferable representations, which can be leveraged to condense the feature and gradient information induced by the original data into a few synthetic images. However, such task distillation under a static pre-trained backbone faces two challenges in CIL: (1) distilled images are optimized under a specific backbone state, which may become incompatible as the model evolves through continual adaptation; (2) the proxy gradients encoded by distilled images must be coordinated with new gradients to construct a balanced update direction that supports sufficient adaptation to new tasks while preserving old knowledge.

We propose ReGMI, a Continual Data Distillation and Gradient Coordination (CDDGC) framework that distills streaming tasks into synthetic images and coordinates their proxy gradients with current gradients. After learning each task, Continual Data Distillation constructs new-task images by matching their gradients to those of the original data. It also refreshes historical images under the updated backbone to reproduce the gradients and features induced by their previous versions under the old backbone. When learning task $t$, Gradient Coordination uses the memory generated or refreshed at the end of task $t-1$ as old-task preservation constraints and coordinates its gradients with the current gradient in the LoRA subspace. Classifier Retraining further uses the consolidated memory to rebalance the classifier.

Our contributions can be summarized as follows:
\begin{itemize}
\item We introduce ReGMI, a CDDGC framework for CIL, which generates and refreshes a few distilled images at each task end, producing a compact memory for the next incremental stage.
\item We couple CDD with a gradient coordinator that treats gradients induced by refreshable distilled memory as old-task constraints in the LoRA subspace and balances them with the current gradient using an adopted Pareto min-norm solver.
\item Extensive experiments demonstrate the effectiveness of ReGMI across four CIL benchmarks and isolate the contributions of its key components.
\end{itemize}

\section{Related Work}
\paragraph{Class-incremental learning.}
Class-incremental learning has been studied through replay, distillation, regularization, and classifier correction \citep{li2016lwf,kirkpatrick2017ewc,lopezpaz2017gem,chaudhry2019agem,buzzega2020dark}. iCaRL combines exemplar replay with nearest-class-mean classification \citep{rebuffi2017icarl}; other methods improve classifier balancing, feature preservation, or expandable representations \citep{hou2019lucir,wu2019large,douillard2020podnet,yan2021der,wang2022foster}. Vision transformers and strong pre-trained models change the stability--plasticity trade-off \citep{dosovitskiy2021vit,wu2022strongptm,zhou2023simplecil,zhang2023slca,zhou2024ease,lu2025vptcpg,sun2025mos}. Parameter-efficient approaches adapt such models using prompts, adapters, or LoRA \citep{wang2022l2p,wang2022dualprompt,smith2023coda,hu2022lora,he2025cllora,lu2026arclvit}. Recent methods exploit textual semantic priors \citep{he2025seca}, align knowledge across subspaces \citep{he2025ckaa}, or reduce interference via gradient projection and task-driven subspace decomposition \citep{he2026loda,liang2024inflora,liu2025loradrs}. Exemplar-free approaches also preserve class information through prototypes, distributions, or other compact representations \citep{goswami2023fecam,li2024fcs,rypesc2024trb,wang2025ekpc}. ReGMI instead encodes historical training signals in refreshable synthetic images.

Related work on domain generalization explores how to preserve class semantics under distribution shifts through language-guided prompt disentanglement and representation alignment \citep{DPR,PADG}, adversarial prompt-guided image synthesis \citep{PAPT}, and multimodal reasoning \citep{RD-MLDG}. Unlike these approaches to unseen domains, ReGMI targets sequentially arriving classes and uses synthetic images to preserve optimization signals across evolving backbone states.

\paragraph{Dataset distillation.}
Dataset distillation \citep{wang2018datasetdistillation} compresses a dataset into a small synthetic set that preserves training utility. Gradient matching \citep{zhao2021dc}, distribution matching \citep{zhao2021dmd}, and trajectory matching \citep{cazenavette2022mtt} are representative paradigms. Later work improves condensation with differentiable augmentation, contrastive signals, feature alignment, and larger-scale synthetic parameterizations \citep{zhao2021dsa,lee2022contrastive,wang2022cafe,cui2023scaling}. The recent LGM formulation adapts distillation to frozen pre-trained vision encoders by matching gradients on the linear probe rather than training an entire model from scratch \citep{cazenavette2025lgm}.

\paragraph{Compact memory in continual learning.}
Compact memories appear in several forms in continual learning, including episodic gradients, selected coresets, latent prototypes, pseudo-features, generated samples, and parameter subspaces \citep{aljundi2019gss,bang2021rainbow,tiwari2022gcr}. The most relevant line stores old knowledge as prototypes or Gaussian parameters and then performs classifier calibration or pseudo-feature replay \citep{goswami2023fecam,li2024fcs}. Such summaries can be too coarse for pre-trained CIL with continued adaptation. Distilled images offer a middle ground: they remain compact, can be stored directly as images, and can preserve richer class evidence than a single latent statistic.

\begin{figure*}[!t]
    \centering
    \includegraphics[width=\textwidth]{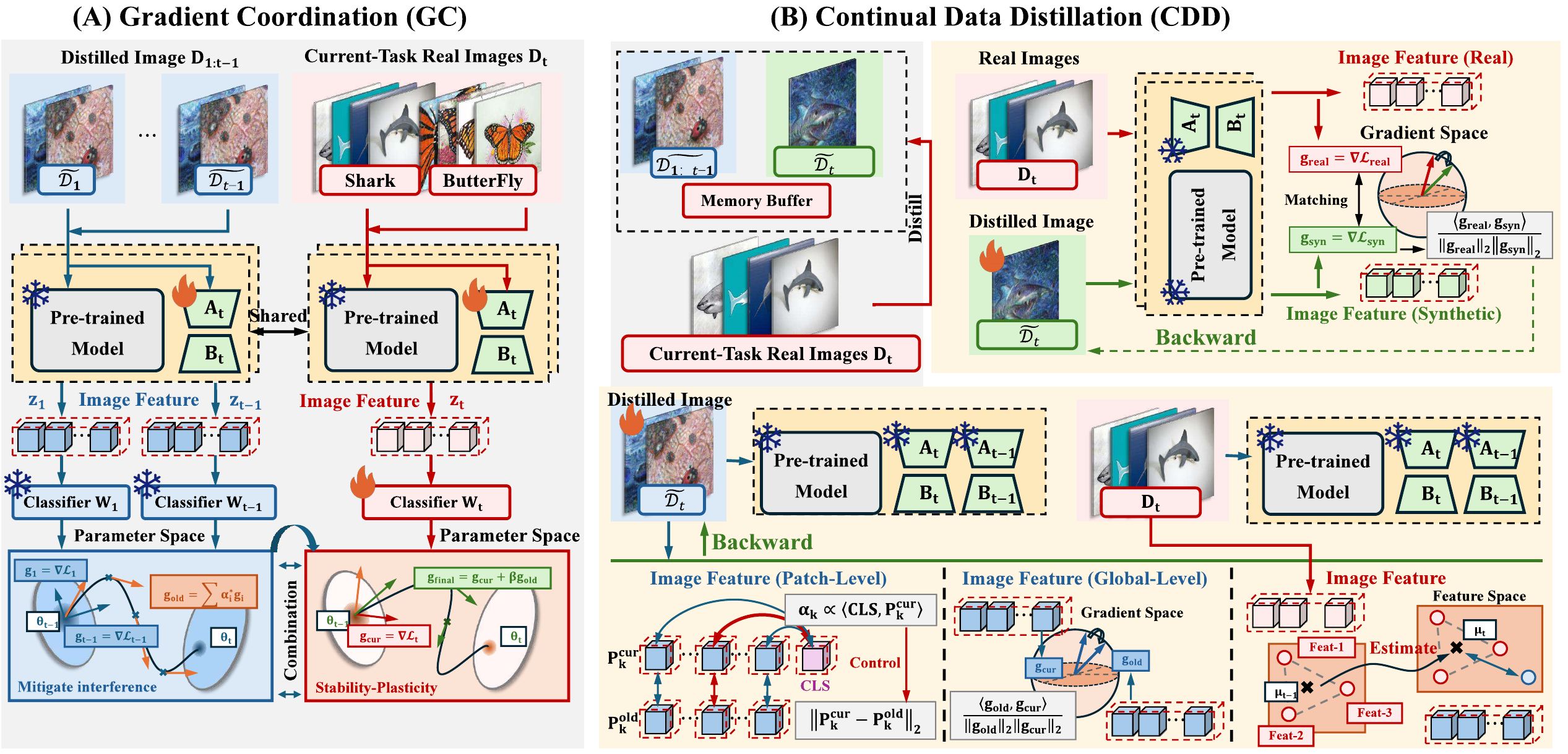}
    \caption{Overall framework of ReGMI. After backbone adaptation, CDD generates distilled images for the current task (upper right) and refreshes historical distilled images (lower right) to prepare the memory for the next task. GC uses the memory prepared at the end of the preceding task, treating its induced gradients as old-task constraints in the LoRA subspace and balancing them with the current-task gradient.}
    \label{fig:pipeline}
\end{figure*}

\section{Method}

\textbf{Problem Formulation.}
We consider Class-Incremental Learning (CIL) over a sequence of $T$ tasks $\{\mathcal{D}_t\}_{t=1}^{T}$. The dataset of the $t$-th task is denoted as $\mathcal{D}_t=\{(\mathbf{x}_i^t,y_i^t)\}_{i=1}^{n_t}, y_i^t\in\mathcal{C}_t$. In CIL, class sets across tasks are disjoint, i.e., $\mathcal{C}_i\cap\mathcal{C}_j=\varnothing$ for $i\neq j$. The objective of CIL is to sequentially train a model on $T$ tasks and perform well on all seen tasks. After task $t$, the model is evaluated over $\mathcal{C}^{(t)}=\cup_{\tau=1}^{t}\mathcal{C}_{\tau}$ without task identity.

We use a pre-trained ViT backbone \citep{dosovitskiy2021vit} and adapt it to sequential tasks via Low-Rank Adaptation (LoRA). The model at task $t$ is written as:
\begin{equation}
f_t(\mathbf{x})=\mathbf{W}_t^\top \phi_{\boldsymbol{\theta}_t}(\mathbf{x}),
\end{equation}
where $\phi_{\boldsymbol{\theta}_t}$ is a frozen pre-trained backbone augmented with learnable LoRA parameters \citep{hu2022lora}, and $\mathbf{W}_t$ is the unified classifier over all seen classes at stage $t$. The goal is to adapt to $\mathcal{D}_t$ while retaining discrimination on all seen classes without storing historical real images.

\textbf{Overall framework.} The core innovation of our method is maintaining a compact distilled proxy memory to store old-task information. After training on the $t$-th task, we freeze the current model and distill the task data into a small synthetic bundle $\widetilde{\mathcal{D}}_t=
\{(\tilde{\mathbf{x}}_j^t,\tilde{y}_j^t)\}_{j=1}^{m_t}$ with $m_t\ll n_t$. The memory available when learning the $t$-th task is $\widetilde{\mathcal{D}}_{<t}=\cup_{\tau=1}^{t-1}\widetilde{\mathcal{D}}_\tau$; it was finalized at the end of task $t-1$.

Our method follows a cross-task lifecycle: (1) during task $t$, Gradient Coordination (GC) adapts the backbone using current data and proxy gradients induced by $\widetilde{\mathcal{D}}_{<t}$, which was finalized after task $t-1$; (2) after task-$t$ backbone adaptation, Continual Data Distillation (CDD) generates $\widetilde{\mathcal{D}}_t$ and refreshes $\widetilde{\mathcal{D}}_{<t}$ under the updated backbone, storing the consolidated memory for task $t+1$; and (3) classifier retraining uses this consolidated memory to rebalance the classifier.


\subsection{Continual Data Distillation (CDD)}
CDD finalizes the distilled memory at the end of each task. It has two parts: generation for the newly learned task and update for old tasks whose distilled images may become stale after backbone adaptation.

\paragraph{Distilled image generation.}
After task $t$ is trained, we freeze the current feature extractor $\phi_{\boldsymbol{\theta}_t}$ and optimize only the image variables in $\widetilde{\mathcal{D}}_t$. The main objective is gradient matching. At each optimization step, CDD randomly initializes a fresh temporary linear classifier $\mathbf{W}_r$ and uses it only as a probe. For each class $c$, the real branch measures the gradient produced by training $\mathbf{W}_r$ on the real class data $(\mathbf{x}_c,y_c)$, while the synthetic branch measures the gradient produced by training the same $\mathbf{W}_r$ on the distilled images $(\tilde{\mathbf{x}}_c,\tilde{y}_c)$ of that class:
\begin{equation}
\begin{aligned}
\mathcal{L}_{\mathrm{real}}
&=\mathcal{L}_{\mathrm{ce}}
\bigl(\mathbf{W}_r^\top\phi_{\boldsymbol{\theta}_t}(\mathbf{x}_c),y_c\bigr),
&\quad
\mathbf{g}_{\mathrm{real}}
&=\nabla_{\mathbf{W}_r}\mathcal{L}_{\mathrm{real}},\\
\mathcal{L}_{\mathrm{syn}}
&=\mathcal{L}_{\mathrm{ce}}
\bigl(\mathbf{W}_r^\top\phi_{\boldsymbol{\theta}_t}(\tilde{\mathbf{x}}_c),\tilde{y}_c\bigr),
&
\mathbf{g}_{\mathrm{syn}}
&=\nabla_{\mathbf{W}_r}\mathcal{L}_{\mathrm{syn}} .
\end{aligned}
\end{equation}
The generation loss is formulated as:
\begin{equation}
\mathcal{L}_{\mathrm{CDD}}^{\mathrm{gen}}
=
1-
\frac{\left\langle
\mathbf{g}_{\mathrm{real}},\mathbf{g}_{\mathrm{syn}}
\right\rangle}
{\|\mathbf{g}_{\mathrm{real}}\|_2\,
 \|\mathbf{g}_{\mathrm{syn}}\|_2}.
\end{equation}
This cosine-distance objective aligns the direction of the classifier update induced by the distilled image with that induced by all real images of the class. Minimizing it therefore preserves the class-level training effect while remaining insensitive to the absolute gradient scale. Both gradients are computed only with respect to the randomly initialized $\mathbf{W}_r$, while the optimizer updates only $\tilde{\mathbf{x}}_c$; the backbone and $\mathbf{W}_r$ remain frozen. Reinitializing the probe at every step prevents the distilled image from encoding a single classifier state and encourages it to reproduce a transferable class-level learning signal.

\paragraph{Interpretation of linear gradient matching.}
For a feature vector $\mathbf{z}$ with class label $c$, let $\mathbf{p}=\operatorname{softmax}(\mathbf{W}_r^\top\mathbf{z})$ and let $\mathbf{e}_c$ denote its one-hot label. The cross-entropy gradient on the linear probe has the form
\begin{equation*}
\nabla_{\mathbf{W}_r}\mathcal{L}_{\mathrm{ce}}
=\mathbf{z}(\mathbf{p}-\mathbf{e}_c)^\top.
\end{equation*}
The real-class gradient averages these outer products over its examples. It captures not only a class feature but also the classification residuals induced by a particular probe. In contrast, directly matching a class mean would not explicitly account for these residuals. By comparing the real and synthetic branches under the same randomly initialized probe, CDD optimizes an image to reproduce this class-dependent learning signal. Since the two branches share a frozen feature extractor, there is no need to unroll a sequence of model-training updates during image generation. The result is an image-space memory that can be re-encoded by subsequent versions of the backbone, rather than a fixed gradient vector tied to the original parameter state.

Following the multi-scale parameterization of \citet{cazenavette2025lgm}, CDD represents each distilled image with a progressive-resolution pyramid rather than optimizing all pixels at full resolution from the beginning. The image starts from a $1\times1$ latent canvas. Every fixed number of gradient-matching steps, CDD inserts a higher-resolution residual level, upsamples all active levels to the target resolution, and sums them to decode the current distilled image. This coarse-to-fine schedule acts as an implicit regularizer: low-resolution levels first capture global class structure, while later levels add discriminative details after the coarse solution has stabilized. It also reduces the high-frequency, backbone-specific artifacts that can arise under direct pixel optimization, improving the robustness and transferability of the distilled image.

\paragraph{Distilled image update.}
After backbone adaptation on task $t$, the classifier gradient induced by an old distilled image under the updated backbone may deviate from the gradient it induced under the preceding backbone. Before finalizing the memory for task $t+1$, CDD therefore constructs a refreshed image for each old task $\tau<t$ by combining the old backbone and the old distilled image as a teacher with the current backbone as the student. Let $\tilde{\mathbf{x}}^{\old}_{\tau}$ be the stored distilled image and $\tilde{\mathbf{x}}^{\new}_{\tau}$ be its trainable refreshed copy. The old image is evaluated by the frozen old backbone $\phi_{\boldsymbol{\theta}_{t-1}}$, while the refreshed image is evaluated by the frozen current backbone $\phi_{\boldsymbol{\theta}_t}$. We apply the same sampled augmentation $a(\cdot)$ to the teacher and student images before feature extraction. This paired transformation makes the update reflect backbone drift rather than augmentation noise, while varying the transformation across iterations discourages overfitting to a single image appearance and improves view robustness. We compute:
\begin{equation}
\begin{aligned}
\mathbf{z}^{\old}
&=\phi_{\boldsymbol{\theta}_{t-1}}
\bigl(a(\tilde{\mathbf{x}}^{\old}_{\tau})\bigr),
&\qquad
\mathbf{z}^{\new}
&=\phi_{\boldsymbol{\theta}_t}
\bigl(a(\tilde{\mathbf{x}}^{\new}_{\tau})\bigr).
\end{aligned}
\end{equation}
Using a temporary classifier \(\mathbf{W}_r\), we compute the teacher and student gradients as follows, treating the teacher gradient as a detached target:
\begin{equation}
\begin{aligned}
\mathbf{g}^{\old}_{\tau}
&=\nabla_{\mathbf{W}_r}\mathcal{L}_{\mathrm{ce}}
\bigl(\mathbf{W}_r^\top \mathbf{z}^{\old},\tilde{y}_{\tau}\bigr),\\
\mathbf{g}^{\new}_{\tau}
&=\nabla_{\mathbf{W}_r}\mathcal{L}_{\mathrm{ce}}
\bigl(\mathbf{W}_r^\top \mathbf{z}^{\new},\tilde{y}_{\tau}\bigr).
\end{aligned}
\end{equation}
The refreshed image is then optimized by:
\begin{equation}
\mathcal{L}_{\mathrm{gm}}^{\mathrm{upd}}
=
1-
\frac{\left\langle
\mathbf{g}^{\old}_{\tau},\mathbf{g}^{\new}_{\tau}
\right\rangle}
{\|\mathbf{g}^{\old}_{\tau}\|_2\,
 \|\mathbf{g}^{\new}_{\tau}\|_2}.
\end{equation}
The gradient of this loss is back-propagated through $\mathbf{g}^{\new}_{\tau}$ to the image variables $\tilde{\mathbf{x}}^{\new}_{\tau}$ only; the old backbone, current backbone, and $\mathbf{W}_r$ are frozen.

To constrain the update under semantic drift, CDD estimates a current-backbone class center for every seen class. For a new class $c\in\mathcal{C}_t$, the mean is the average feature of its real training images:
\begin{equation}
\boldsymbol{\mu}_c^t
=\frac{1}{|\mathcal{D}_{t,c}|}
\sum_{(\mathbf{x},y)\in\mathcal{D}_{t,c}}
\phi_{\boldsymbol{\theta}_t}(\mathbf{x}).
\end{equation}
For old classes $c\in\mathcal{C}_{<t}$, we use the current task's mean feature shift between the preceding and current backbones to estimate the overall mean drift. Adding it to each stored old-class center yields the detached current-space target $\boldsymbol{\mu}_c^t$.

Let the class-wise mean feature of the refreshed images be:
\begin{equation*}
\bar{\mathbf{z}}_{\tau,c}^{\new}
=
\frac{1}{|\widetilde{\mathcal{D}}_{\tau,c}^{\new}|}
\sum_{\tilde{\mathbf{x}}\in\widetilde{\mathcal{D}}_{\tau,c}^{\new}}
\phi_{\boldsymbol{\theta}_t}(\tilde{\mathbf{x}}).
\end{equation*}
For the classes $\mathcal{C}_b$ in the refresh batch, the mean loss is:
\begin{equation}
\mathcal{L}_{\mathrm{mean}}^{\mathrm{upd}}
=
\frac{1}{|\mathcal{C}_b|}
\sum_{c\in\mathcal{C}_b}
\left\|\bar{\mathbf{z}}_{\tau,c}^{\new}-\boldsymbol{\mu}_c^t\right\|_2^2 .
\end{equation}
Finally, CDD constrains local patch-token distributions. Let $\mathbf{P}^{\old}$ be the patch tokens obtained by feeding the old distilled image into the old backbone, and let $\mathbf{P}^{\new}$ and $\mathbf{z}^{\new}$ be the patch tokens and class token obtained by feeding the refreshed image into the current backbone. We weight each patch discrepancy by its normalized angular distance from the current class token:
\begin{equation}
\begin{aligned}
\mathcal{L}_{\mathrm{patch}}^{\mathrm{upd}}
&=
\frac{1}{K}\sum_{k=1}^{K}
\frac{\arccos\!\bigl(\cos(\mathbf{z}^{\new},\mathbf{P}^{\new}_k)\bigr)}
{\pi}\\
&\quad\times
\left\|
\operatorname{norm}(\mathbf{P}^{\new}_k)
-\operatorname{norm}(\mathbf{P}^{\old}_k)
\right\|_2 .
\end{aligned}
\end{equation}
The old patch tokens are detached, so the loss only moves $\tilde{\mathbf{x}}^{\new}_{\tau}$ through the current backbone. The update objective is:
\begin{equation}
\mathcal{L}_{\mathrm{CDD}}^{\mathrm{upd}}
=
\mathcal{L}_{\mathrm{gm}}^{\mathrm{upd}}
+\lambda_{\mu}\mathcal{L}_{\mathrm{mean}}^{\mathrm{upd}}
+\lambda_{\mathrm{patch}}\mathcal{L}_{\mathrm{patch}}^{\mathrm{upd}} .
\end{equation}
CDD back-propagates this objective only to the refreshed image variables and then stores the consolidated bundle as the canonical memory for CR at task $t$ and GC at task $t+1$. Thus, the refresh after task $t$ produces old-task proxies compatible with the backbone state from which task $t+1$ starts.

The three terms impose complementary constraints. Gradient matching preserves the old image's classifier-training direction; mean matching anchors the refreshed representation to a class-level estimate in the current feature space; patch matching transfers local token information from the preceding encoder. In particular, the angular weighting in the patch term assigns a larger penalty to a patch discrepancy when its current representation is less aligned with the class token. These constraints are defined on different outputs of the encoder, so preserving a global gradient does not require that every local token remain unchanged. The old encoder and the stored old image provide the reference, while only the refreshed image is optimized. Importantly, the teacher target is itself a distilled approximation. The refresh mechanism does not reconstruct the discarded real training set or guarantee that every historical training signal is retained after repeated updates.

\subsection{Gradient Coordination (GC)}
When learning task $t$, GC receives the distilled memory finalized at the end of task $t-1$. The image tensors remain fixed throughout task-$t$ backbone training, while their proxy gradients are recomputed under the evolving current backbone. GC coordinates these old-task gradients with the current-task gradient to construct a balanced LoRA update that preserves old knowledge while supporting current-task learning.

Let $\boldsymbol{\Theta}_t$ denote the single set of trainable LoRA parameters being optimized at task $t$; all other backbone weights remain frozen. Both current-task and old-task proxy losses are differentiated with respect to this same parameter set. The current branch uses $\mathbf{W}_t$ to compute a gradient from real data, while each old task $\tau$ uses its corresponding classification head $\mathbf{W}_\tau\in\{\mathbf{W}_1,\ldots,\mathbf{W}_{t-1}\}$ to compute a gradient from the distilled images finalized after task $t-1$:
\begin{equation}
\begin{aligned}
\mathbf{g}_{\mathrm{cur}}
&=\nabla_{\boldsymbol{\Theta}_t}
\mathcal{L}_{\mathrm{cosface}}(\mathbf{W}_t^\top \mathbf{z}_t,y),\\
\mathbf{g}_{\tau}
&=\nabla_{\boldsymbol{\Theta}_t}
\mathcal{L}_{\mathrm{cosface}}
\left(\mathbf{W}_\tau^\top
\phi_{\boldsymbol{\theta}_t}(\tilde{\mathbf{x}}_\tau),
\tilde{y}_\tau\right).
\end{aligned}
\end{equation}
The index $\tau$ identifies the old-task distilled data and classification head, not a separate LoRA parameter space. Therefore, $\mathbf{g}_{\mathrm{cur}}$ and all $\mathbf{g}_{\tau}$ share the same dimension and coordinate ordering in $\boldsymbol{\Theta}_t$, allowing them to be stacked and combined directly. These old-task gradients are not assumed to equal gradients from discarded real data; they are recursively maintained approximations induced by CDD's refreshable memory.

Accurate task-wise proxies still do not specify how they should be combined. Uniform averaging ignores their unequal norms and pairwise angles, so a large gradient may dominate or opposed gradients may cancel. We therefore seek a shared preservation direction that remains aligned even with the least-supported convex combination of old-task proxy gradients, while controlling its magnitude to prevent an excessively large update. Inspired by Pareto-optimized online CL \citep{wu2024paretocl}, let $\boldsymbol{\alpha}\in\Delta^{t-2}$ assign nonnegative weights to the $t-1$ old tasks, where $\Delta^{t-2}=\{\boldsymbol{\alpha}\in\mathbb{R}_{+}^{t-1}\mid\sum_{\tau=1}^{t-1}\alpha_\tau=1\}$. GC formulates this robust coordination as:
\begin{equation}
\max_{\mathbf{v}}\ \min_{\boldsymbol{\alpha}\in\Delta^{t-2}}
\left\{
\left\langle
\sum_{\tau=1}^{t-1}\alpha_\tau\mathbf{g}_\tau,\mathbf{v}
\right\rangle
-\frac{1}{2}\|\mathbf{v}\|_2^2
\right\}.
\label{eq:gc-saddle}
\end{equation}
Here, the inner minimization identifies the old-task mixture with the weakest agreement with a candidate direction, whereas the outer maximization finds a common direction $\mathbf{v}$ that improves this worst-case alignment. The quadratic term regularizes its magnitude and keeps the solution bounded. Let $(\mathbf{v}^{\star},\boldsymbol{\alpha}^{\star})$ denote the saddle-point solution. Unlike prior Pareto replay, which computes task gradients from retained real examples, GC evaluates the distilled images finalized after task $t-1$ with the current backbone and coordinates their proxy gradients only in the trainable LoRA subspace. The resulting old-task direction is combined with the current gradient as follows:
\begin{equation}
\begin{aligned}
\mathbf{g}_{\mathrm{old}}
&=\mathbf{v}^{\star},\\
\mathbf{g}_{\mathrm{final}}
&=\mathbf{g}_{\mathrm{cur}}+\beta \mathbf{g}_{\mathrm{old}} .
\end{aligned}
\label{eq:gc-final}
\end{equation}
During back-propagation, GC writes $\mathbf{g}_{\mathrm{final}}$ to the shared trainable LoRA parameters $\boldsymbol{\Theta}_t$.

\paragraph{Geometry of the preservation direction.}
Let $G$ denote the matrix whose columns are the old-task proxy gradients. For a fixed $\boldsymbol{\alpha}$, maximizing the objective in Eq.~\eqref{eq:gc-saddle} over $\mathbf{v}$ gives $\mathbf{v}=G\boldsymbol{\alpha}$. The corresponding dual minimization is the minimum-norm problem
\begin{equation*}
\boldsymbol{\alpha}^{\star}\in
\arg\min_{\boldsymbol{\alpha}\in\Delta^{t-2}}
\frac{1}{2}\|G\boldsymbol{\alpha}\|_2^2,
\qquad \mathbf{v}^{\star}=G\boldsymbol{\alpha}^{\star}.
\end{equation*}
Thus, $\mathbf{v}^{\star}$ is the point in the convex hull of the old-task gradients nearest the origin. The projection property implies $\langle\mathbf{g}_\tau,\mathbf{v}^{\star}\rangle\geq\|\mathbf{v}^{\star}\|_2^2$ for every old task $\tau$. When the direction is nonzero, its negative is consequently a common first-order descent direction for the proxy losses. With only one old task, the solution reduces to that task's proxy gradient; if the convex hull contains zero, the common preservation direction vanishes. The final update in Eq.~\eqref{eq:gc-final} additionally contains the current gradient, so it is not guaranteed to decrease every historical loss. Instead, the coefficient $\beta$ explicitly balances the preservation signal and current-task adaptation. At the initial task, there are no historical proxies to coordinate.

\subsection{Classifier Retraining (CR)}
At the end of each task, we freeze $\phi_{\boldsymbol{\theta}_t}$ and retrain only the classifier head using the accumulated distilled memory $\widetilde{\mathcal{D}}_{\le t}=\widetilde{\mathcal{D}}_1\cup\cdots\cup\widetilde{\mathcal{D}}_t$. The classifier-head retraining objective is:
\begin{equation}
\begin{aligned}
\mathcal{L}_{\mathrm{ca}}
&=
\frac{1}{|\widetilde{\mathcal{D}}_{\le t}|}
\sum_{(\tilde{\mathbf{x}},\tilde{y})\in\widetilde{\mathcal{D}}_{\le t}}
\mathcal{L}_{\mathrm{ce}}
\bigl(h_{\mathbf{W}}(\phi_{\boldsymbol{\theta}_t}(\tilde{\mathbf{x}})),\tilde{y}\bigr),
\end{aligned}
\end{equation}
and only $\mathbf{W}$ is updated. This retraining step rebalances the unified classifier over all seen proxy features and mitigates old/new decision-boundary bias.

\begin{table*}[!t]
\centering
{\small
\setlength{\tabcolsep}{1.6pt}
\begin{tabular}{@{}lcccccccc@{}}
\toprule
\multirow{2}{*}{Method}
& \multicolumn{2}{c}{ImageNet-R}
& \multicolumn{2}{c}{ImageNet-A}
& \multicolumn{2}{c}{CUB-200}
& \multicolumn{2}{c}{CIFAR-100} \\
\cmidrule(lr){2-3}\cmidrule(lr){4-5}\cmidrule(lr){6-7}\cmidrule(lr){8-9}
& $\mathcal{A}_{\mathrm{Last}}\uparrow$ & $\mathcal{A}_{\mathrm{Avg}}\uparrow$
& $\mathcal{A}_{\mathrm{Last}}\uparrow$ & $\mathcal{A}_{\mathrm{Avg}}\uparrow$
& $\mathcal{A}_{\mathrm{Last}}\uparrow$ & $\mathcal{A}_{\mathrm{Avg}}\uparrow$
& $\mathcal{A}_{\mathrm{Last}}\uparrow$ & $\mathcal{A}_{\mathrm{Avg}}\uparrow$ \\
\midrule
CODA-Prompt~\citeyearpar{smith2023coda}      & $72.82{\pm}0.50$ & $78.13{\pm}0.52$ & -- & -- & -- & -- & $87.00{\pm}0.31$ & $90.68{\pm}1.02$ \\
SLCA~\citeyearpar{zhang2023slca}             & $78.95{\pm}0.36$ & $83.20{\pm}0.23$ & -- & -- & $86.13{\pm}0.57$ & $91.75{\pm}0.42$ & $90.30{\pm}0.43$ & $93.32{\pm}0.99$ \\
VQ-Prompt~\citeyearpar{jiao2024vqprompt}      & $75.68{\pm}0.23$ & $80.02{\pm}0.18$ & -- & -- & $86.47{\pm}0.40$ & $91.37{\pm}0.54$ & $90.27{\pm}0.06$ & $93.10{\pm}0.84$ \\
EASE~\citeyearpar{zhou2024ease}               & $75.91{\pm}0.17$ & $81.38{\pm}0.29$ & $54.93{\pm}1.14$ & $63.92{\pm}0.76$ & $85.04{\pm}1.42$ & $90.93{\pm}1.03$ & $88.22{\pm}0.44$ & $92.02{\pm}0.76$ \\
InfLoRA+CA~\citeyearpar{liang2024inflora}     & $78.78{\pm}0.31$ & $83.37{\pm}0.54$ & -- & -- & -- & -- & $91.39{\pm}0.27$ & $94.06{\pm}0.88$ \\
SSIAT~\citeyearpar{tan2024ssiat}              & $79.55{\pm}0.27$ & $83.70{\pm}0.38$ & $\underline{62.65{\pm}1.28}$ & $\underline{71.14{\pm}1.24}$ & $89.68{\pm}0.48$ & $93.67{\pm}0.46$ & $91.41{\pm}0.14$ & $\mathbf{94.27{\pm}0.75}$ \\
VPT-CPG~\citeyearpar{lu2025vptcpg}            & $78.63{\pm}0.52$ & -- & -- & -- & -- & -- & $90.63{\pm}0.44$ & -- \\
MOS~\citeyearpar{sun2025mos}                  & $77.68{\pm}0.41$ & $82.06{\pm}0.53$ & $54.75{\pm}1.09$ & $63.32{\pm}2.38$ & $89.97{\pm}0.32$ & $93.43{\pm}0.60$ & $\underline{91.53{\pm}0.35}$ & $\underline{94.21{\pm}0.91}$ \\
CL-LoRA~\citeyearpar{he2025cllora}            & $79.78{\pm}0.17$ & $85.10{\pm}0.67$ & $57.12{\pm}1.31$ & $68.17{\pm}1.91$ & $76.28{\pm}2.70$ & $86.81{\pm}1.24$ & $87.47{\pm}0.60$ & $91.37{\pm}1.30$ \\
LoRA-DRS~\citeyearpar{liu2025loradrs}         & $75.96{\pm}0.36$ & $81.82{\pm}0.85$ & $57.58{\pm}0.79$ & $66.72{\pm}0.79$ & $87.58{\pm}0.28$ & $92.30{\pm}0.61$ & $90.03{\pm}0.07$ & $93.24{\pm}0.97$ \\
EWC-LoRA~\citeyearpar{zheng2026ewclora}       & $72.86{\pm}0.79$ & $78.95{\pm}0.86$ & $59.89{\pm}0.26$ & $68.33{\pm}0.67$ & -- & -- & $87.91{\pm}0.57$ & $92.27{\pm}0.39$ \\
ARCL-ViT~\citeyearpar{lu2026arclvit}          & $81.17{\pm}0.59$ & -- & -- & -- & -- & -- & $90.87{\pm}0.26$ & -- \\
\midrule
ReGMI w/o CR (Ours)                   & $\underline{81.83{\pm}0.42}$ & $\underline{85.88{\pm}0.33}$ & $53.87{\pm}1.21$ & $68.77{\pm}0.89$ & $\underline{91.05{\pm}0.27}$ & $\underline{93.97{\pm}0.42}$ & $91.44{\pm}0.33$ & $93.79{\pm}0.33$ \\
ReGMI (Ours)                          & $\mathbf{82.22{\pm}0.29}$ & $\mathbf{86.18{\pm}0.27}$ & $\mathbf{63.88{\pm}1.16}$ & $\mathbf{73.35{\pm}1.24}$ & $\mathbf{91.72{\pm}0.47}$ & $\mathbf{94.23{\pm}0.31}$ & $\mathbf{91.75{\pm}0.63}$ & $94.16{\pm}0.42$ \\
\bottomrule
\end{tabular}
}
\caption{Last and average accuracy under the 10-task protocol. VPT-CPG reports final average accuracy only, shown as $\mathcal{A}_{\mathrm{Last}}$. Dashes denote unavailable results; ReGMI variants report three trials.}
\label{tab:main-results}
\end{table*}

\begin{table*}[!t]
\centering
{\footnotesize
\setlength{\tabcolsep}{1.15pt}
\begin{tabular}{@{}lcccccccc@{}}
\toprule
\multirow{2}{*}{Method}
& \multicolumn{4}{c}{ImageNet-R}
& \multicolumn{4}{c}{CIFAR-100} \\
\cmidrule(lr){2-5}\cmidrule(lr){6-9}
& \multicolumn{2}{c}{5 Tasks}
& \multicolumn{2}{c}{20 Tasks}
& \multicolumn{2}{c}{5 Tasks}
& \multicolumn{2}{c}{20 Tasks} \\
\cmidrule(lr){2-3}\cmidrule(lr){4-5}\cmidrule(lr){6-7}\cmidrule(lr){8-9}
& $\mathcal{A}_{\mathrm{Last}}\uparrow$
& $\mathcal{A}_{\mathrm{Avg}}\uparrow$
& $\mathcal{A}_{\mathrm{Last}}\uparrow$
& $\mathcal{A}_{\mathrm{Avg}}\uparrow$
& $\mathcal{A}_{\mathrm{Last}}\uparrow$
& $\mathcal{A}_{\mathrm{Avg}}\uparrow$
& $\mathcal{A}_{\mathrm{Last}}\uparrow$
& $\mathcal{A}_{\mathrm{Avg}}\uparrow$ \\
\midrule
SLCA~\citeyearpar{zhang2023slca}             & $81.01{\pm}0.11$ & $84.18{\pm}0.28$ & $77.23{\pm}0.40$ & $82.21{\pm}0.49$ & $91.30{\pm}0.54$ & $93.97{\pm}0.56$ & $88.54{\pm}0.35$ & $92.66{\pm}0.78$ \\
EASE~\citeyearpar{zhou2024ease}               & $76.75{\pm}0.41$ & $81.14{\pm}0.31$ & $73.90{\pm}0.61$ & $80.26{\pm}0.52$ & $89.53{\pm}0.15$ & $92.64{\pm}0.73$ & $86.30{\pm}0.36$ & $90.80{\pm}0.99$ \\
SSIAT~\citeyearpar{tan2024ssiat}              & $80.52{\pm}0.07$ & $84.25{\pm}0.31$ & $78.35{\pm}0.34$ & $82.39{\pm}0.42$ & $92.01{\pm}0.15$ & $94.37{\pm}0.68$ & $90.07{\pm}0.44$ & $\underline{93.52{\pm}0.65}$ \\
InfLoRA+CA~\citeyearpar{liang2024inflora}     & $80.92{\pm}0.28$ & $84.22{\pm}0.30$ & $76.50{\pm}0.30$ & $81.57{\pm}0.34$ & $92.28{\pm}0.06$ & $94.46{\pm}0.63$ & $\underline{90.39{\pm}0.01}$ & $93.32{\pm}0.72$ \\
VPT-CPG~\citeyearpar{lu2025vptcpg}            & -- & -- & -- & -- & -- & -- & $88.08{\pm}0.77$ & -- \\
MOS~\citeyearpar{sun2025mos}                  & $78.76{\pm}0.17$ & $82.37{\pm}0.26$ & $75.16{\pm}0.59$ & $80.53{\pm}0.70$ & $92.31{\pm}0.20$ & $94.44{\pm}0.74$ & $89.43{\pm}0.37$ & $92.95{\pm}0.79$ \\
CL-LoRA~\citeyearpar{he2025cllora}            & -- & -- & $77.20{\pm}0.66$ & $\underline{83.45{\pm}0.56}$ & -- & -- & $83.75{\pm}1.39$ & $88.98{\pm}1.87$ \\
LoRA-DRS~\citeyearpar{liu2025loradrs}         & -- & -- & $74.96{\pm}0.17$ & $80.66{\pm}0.67$ & -- & -- & $88.76{\pm}0.22$ & $92.35{\pm}0.90$ \\
ARCL-ViT~\citeyearpar{lu2026arclvit}          & -- & -- & $\underline{79.40{\pm}0.56}$ & -- & -- & -- & -- & -- \\
EWC-LoRA~\citeyearpar{zheng2026ewclora}       & $76.36{\pm}0.21$ & $81.43{\pm}0.13$ & $70.18{\pm}1.06$ & $77.06{\pm}0.54$ & $89.98$ & -- & $85.46$ & -- \\
\midrule
ReGMI w/o CR (Ours)                & $\underline{82.40{\pm}0.47}$ & $\underline{87.10{\pm}0.30}$ & $78.12{\pm}0.37$ & $83.26{\pm}0.48$ & $\underline{92.39{\pm}0.34}$ & $\underline{94.52{\pm}0.41}$ & $89.73{\pm}0.28$ & $93.49{\pm}0.72$\\
ReGMI (Ours)                       & $\mathbf{82.78{\pm}0.27}$ & $\mathbf{87.35{\pm}0.39}$ & $\mathbf{79.83{\pm}0.42}$ & $\mathbf{84.40{\pm}0.39}$ & $\mathbf{92.62{\pm}0.36}$ & $\mathbf{95.14{\pm}0.23}$ & $\mathbf{90.44{\pm}0.27}$ & $\mathbf{93.87{\pm}0.46}$ \\
\bottomrule
\end{tabular}
}
\captionof{table}{Last and average accuracy on ImageNet-R and CIFAR-100 under the 5- and 20-task protocols. Dashes denote unavailable results; ReGMI reports three trials.}
\label{tab:imagenet-r-long}
\end{table*}

\section{Experiments}
\subsection{Experimental Setup}
We evaluate on four public class-incremental benchmarks. ImageNet-R \citep{hendrycks2021many} is generated by applying artistic renditions to 200 ImageNet classes. It contains 200 categories, and we split it into 5, 10, and 20 tasks, with each task containing 40, 20, and 10 classes, respectively. CIFAR-100 \citep{krizhevsky2009learning} contains 100 categories and is split into 5, 10, and 20 tasks with 20, 10, and 5 classes per task; the main comparison reports the 10-task setting. CUB-200 \citep{wah2011cub} is a fine-grained bird dataset with 200 classes, and ImageNet-A \citep{hendrycks2021natural} contains naturally occurring hard ImageNet examples from 200 classes. Both CUB-200 and ImageNet-A use 10-task splits with 20 classes per task.

To ensure a fair comparison, all methods use the same ViT-B/16-IN21K pre-trained model and task partitions. The uniformly re-evaluated baselines additionally use identical random seeds and class orders. Let $R_{t,j}$ denote the test accuracy on task $j$ after learning task $t$. We define final average accuracy as $\mathcal{A}_{\mathrm{Last}}=\frac{1}{T}\sum_{j=1}^{T}R_{T,j}$ and average incremental accuracy as $\mathcal{A}_{\mathrm{Avg}}=\frac{1}{T}\sum_{t=1}^{T}\frac{1}{t}\sum_{j=1}^{t}R_{t,j}$: the former measures terminal retention, whereas the latter summarizes performance throughout the learning trajectory. All ReGMI experiments are repeated three times using random seeds 1993, 1996, and 1997, and the results are reported as averages over the three runs.

\subsection{Implementation Details}
All experiments use a ViT-B/16-IN21K backbone with rank-32 LoRA on the key/value projections and run on two NVIDIA RTX 4090 GPUs. We train task 0 for 20 epochs and subsequent tasks for 10 epochs using SGD with a learning rate of 0.01 and cosine annealing. We retain one distilled image per class.

CDD generation uses linear gradient matching with an image learning rate of 0.002 for 5000 iterations in 5-task splits and 3500 iterations in 10- and 20-task splits. The progressive pyramid grows from $1\times1$ to $256\times256$, and each finalized image is stored as a $224\times224$ RGB FP8 tensor. At the end of task $t$, historical images are refreshed for 60 iterations with a learning rate of $5\times10^{-4}$; the resulting memory is held fixed and used by GC at task $t+1$. GC uses a guidance coefficient of 0.5, and CR uses SGD with a learning rate of 0.01.

\subsection{Comparison with State-of-the-Art Methods}

We compare ReGMI with state-of-the-art pre-trained CIL approaches, including prompt-based methods \citep{smith2023coda,jiao2024vqprompt,lu2025vptcpg}, representation- and classifier-based methods \citep{zhang2023slca,zhou2024ease,tan2024ssiat,sun2025mos}, and LoRA-based methods \citep{liang2024inflora,he2025cllora,liu2025loradrs,zheng2026ewclora}, on four benchmarks under 5-, 10-, and 20-task settings, as shown in Tables~\ref{tab:main-results} and~\ref{tab:imagenet-r-long}. ReGMI w/o CR denotes the variant before classifier retraining, whereas ReGMI includes classifier retraining using the maintained distilled images.
The results demonstrate the effectiveness of ReGMI. ReGMI w/o CR already surpasses the strongest baselines in $\mathcal{A}_{\mathrm{Last}}$ by 1.39 and 0.66 points on 5-task and 10-task ImageNet-R, respectively, and by 1.08 points on 10-task CUB-200. With classifier retraining, ReGMI achieves the best performance across all ImageNet-R settings, improving over the strongest competitors by an average of 1.08 points in $\mathcal{A}_{\mathrm{Last}}$ and 1.71 points in $\mathcal{A}_{\mathrm{Avg}}$ across the three task granularities. It also leads on 10-task ImageNet-A and CUB-200. On CIFAR-100, ReGMI ranks first in $\mathcal{A}_{\mathrm{Last}}$ across all protocols and in $\mathcal{A}_{\mathrm{Avg}}$ for 5 and 20 tasks, while trailing SSIAT by only 0.11 points in 10-task $\mathcal{A}_{\mathrm{Avg}}$. The gains are larger on ImageNet-R and ImageNet-A, whose visual and distribution shifts demand backbone adaptation.

\paragraph{Effect of task granularity.}
Changing the number of tasks changes how frequently the representation and memory are updated while keeping the total number of classes fixed. On ImageNet-R, moving from five to twenty tasks decreases the final accuracy of full ReGMI from 82.78 to 79.83, while the average accuracy decreases from 87.35 to 84.40. Nevertheless, ReGMI retains the highest reported values of both metrics at each granularity. The 20-task protocol is also a setting where classifier retraining changes the ranking: the version without CR achieves 78.12 final accuracy, whereas the complete method obtains 79.83. On ImageNet-A, the difference between the variants with and without CR is especially pronounced (63.88 versus 53.87 in final accuracy), indicating that head rebalancing is an important part of the full method rather than a negligible post-processing step. Since both variants share the same backbone-adaptation procedure, these comparisons help distinguish the contribution of the final classifier from that of the preceding stages.

\begin{table}[!ht]
\centering

{\footnotesize
\setlength{\tabcolsep}{1.5pt}
\begin{tabular}{@{}lcccc@{}}
\toprule
& \multicolumn{2}{c}{10T ImageNet-R} & \multicolumn{2}{c}{5T CIFAR-100} \\
\cmidrule(lr){2-3}\cmidrule(lr){4-5}
Config. & Last$\uparrow$ & Avg.$\uparrow$ & Last$\uparrow$ & Avg.$\uparrow$ \\
\midrule
Base & $79.36{\pm}0.57$ & $84.58{\pm}0.67$ & $86.19{\pm}0.21$ & $89.22{\pm}0.71$ \\
+Gen & $80.81{\pm}0.16$ & $85.47{\pm}0.36$ & $88.24{\pm}0.86$ & $91.09{\pm}1.32$ \\
+Upd & $81.20{\pm}0.32$ & $85.52{\pm}0.42$ & $90.33{\pm}0.57$ & $92.12{\pm}0.33$ \\
+GC & $81.83{\pm}0.14$ & $85.88{\pm}0.35$ & $92.39{\pm}0.27$ & $94.52{\pm}0.41$ \\
+CR & $\mathbf{82.22{\pm}0.07}$ & $\mathbf{86.18{\pm}0.27}$ & $\mathbf{92.62{\pm}0.36}$ & $\mathbf{95.14{\pm}0.23}$ \\
\bottomrule
\end{tabular}
}
\caption{Cumulative component ablation.}
\label{tab:memory-component-ablation}

\end{table}

\subsection{Ablation Study}
Table~\ref{tab:memory-component-ablation} adds the four ReGMI components cumulatively on 10-task ImageNet-R and 5-task CIFAR-100. CDD-Gen creates current-task distilled images, CDD-Upd refreshes historical images after backbone adaptation to prepare the next task's memory, GC uses the memory finalized at the preceding task to guide LoRA updates, and CR retrains the classifier head. The last row reports the full configuration. On ImageNet-R, CDD-Gen improves final accuracy by 1.45 points over Base, while CDD-Upd adds 0.39 points. GC provides a further 0.63-point improvement by coordinating the proxy and current gradients. On CIFAR-100, the successive additions of CDD-Gen, CDD-Upd, and GC improve final accuracy by 2.05, 2.09, and 2.06 points, respectively. CR yields the strongest final and average accuracy on both datasets.

\begin{figure*}[!t]
\begingroup

\centering
{\normalsize
\setlength{\tabcolsep}{3.0pt}

\begin{tabular*}{\textwidth}{@{\extracolsep{\fill}}lccr@{}}
\toprule
Method & Symbolic replay payload (bits) & ImageNet-R substitution & \shortstack[r]{Actual MB\\(ratio)} \\
\midrule
ReGMI (Ours) & $K(3HWb_x)$ & $m=1,\ H=W=224,\ b_x=8$ & 30.11 ($1\times$) \\
iCaRL & $Km(3HWb_x)$ & $m=20,\ H=W=224,\ b_x=8$ & 602.11 ($20\times$) \\
DER++ & $Km(3HWb_x+Db_f)$ & $m=20,\ H=W=224,\ b_x=b_f=32$ & 2411.65 ($80.1\times$) \\
Rainbow Memory & $Km(3HWb_x)$ & $m=20,\ H=W=224,\ b_x=8$ & 602.11 ($20\times$) \\
GCR & $Km[3HWb_x+(D+1)b_f]$ & $m=4,\ H=W=224,\ b_x=b_f=32$ & 482.33 ($16.0\times$) \\
\bottomrule
\end{tabular*}
}
\captionof{table}{Replay-memory storage on ImageNet-R with $K=D=200$; only persistent replay payloads are counted.}
\label{tab:storage-analysis}

\includegraphics[width=\textwidth]{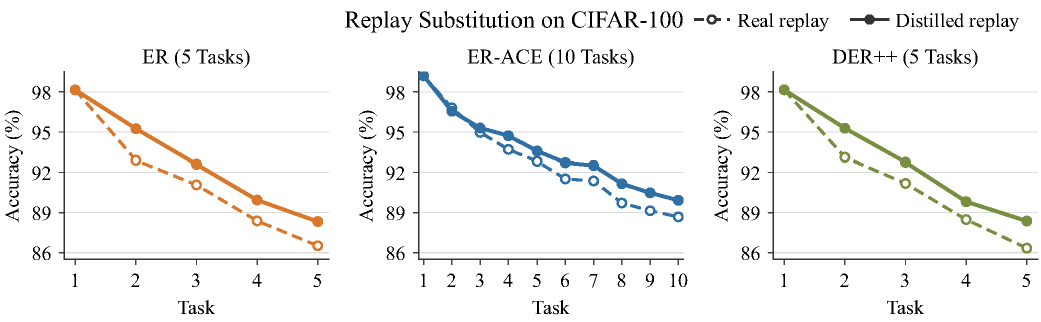}
\captionof{figure}{CIFAR-100 replay substitution. For each learner, the real images in its replay stream are replaced by ReGMI distilled images while all other settings remain unchanged. Dashed/open curves denote real replay; solid/filled curves denote distilled replay.}
\label{fig:semantic-replay-top1}

\endgroup
\end{figure*}

\subsection{Further Analysis}

\paragraph{Storage cost of distilled images.}
Table~\ref{tab:storage-analysis} counts only persistent replay payloads, where $K$ is the class count, $m$ the items per class, $H\times W$ the image resolution, $D$ the feature/logit dimension, and $b_x,b_f$ their precision. Ratios in the Actual MB column are normalized to ReGMI. On ImageNet-R, ReGMI uses $30.11$ MB versus $482.33$--$2411.65$ MB for conventional replay. With one image per class, the replay payload scales linearly with the number of seen classes and is 20 times smaller than iCaRL and Rainbow Memory, which store 20 exemplars per class.

For an eight-bit RGB image at resolution $224\times224$, the per-class payload is $3\times224^2$ bytes, independent of the original class size. The comparison isolates the stored replay samples and associated sample-level information, not peak GPU memory, model parameters, or temporary optimization state. In particular, the extra computation required to synthesize and refresh the images is not quantified by the storage ratios. The class-center statistics, retained classification heads, and reference encoder used by the refresh procedure are also outside the replay-payload accounting; these states should be included in a total-memory comparison. Consequently, the compactness of the replay payload should be distinguished from end-to-end training efficiency.

\paragraph{Semantic information retained by distilled replay.}
To isolate replay content, we use ER, ER-ACE, and DER++ as unchanged host learners on CIFAR-100. Each method keeps its model, objective, optimizer, augmentation, update schedule, task order, replay frequency, and evaluation protocol; only the real images sampled from replay memory are replaced with ReGMI distilled images. ER and DER++ use 5 tasks, whereas ER-ACE uses 10. Figure~\ref{fig:semantic-replay-top1} shows that the substitution improves the trajectories and raises final accuracy by 1.81, 1.24, and 2.03 points for ER, ER-ACE, and DER++, respectively. The gains across replay objectives and task granularities indicate that ReGMI images retain transferable semantic training signals.

\paragraph{Distilled-Image Visualization.}

\begin{figure}[!t]
\centering
\includegraphics[width=\columnwidth]{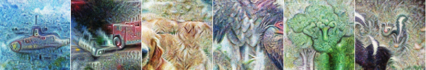}
\caption{Distilled images for the first six classes of ImageNet-R.}
\label{fig:imagenet-r5-task0-full}
\end{figure}

Figure~\ref{fig:imagenet-r5-task0-full} shows distilled images for the first six ImageNet-R classes. The complete task-0 gallery is provided in Appendix~\ref{app:gallery}.

\paragraph{Distilled Memory Fidelity Benchmark (DMFB).}
DMFB evaluates the quality of the information stored in the distilled memory independently during continual training. After stage $t$, we freeze the backbone, discard its classifier and all real training images, initialize a fresh linear head, and train it only on features of $\widetilde{\mathcal{D}}_{\le t}$, which contains one distilled image per seen class. The new head is evaluated on real test images from all seen classes; no real training sample or old classifier weight is reused. The DMFB score is this class-incremental top-1 accuracy, and Average summarizes the stage-wise scores. In Table~\ref{tab:dmfb}, Full is the original ReGMI model, and w/o Upd. applies the same evaluation protocol to distilled images that are not refreshed after their initial construction. Higher DMFB therefore means that memory alone supports a class boundary that transfers to real images; its gap to Full measures information not recoverable from memory alone. Across both datasets, historically refreshed distilled memory consistently outperforms its unrefreshed counterpart, demonstrating the importance of updating distilled images to accommodate backbone drift. At the final stage of ImageNet-R, refresh improves the probe accuracy from 64.13 to 78.93, narrowing the gap to Full from 18.52 to 3.72 points. On CIFAR-100, the corresponding probe accuracy increases from 83.10 to 88.88.

The stage-wise results provide a more direct view of the effect of refreshing historical images than final model accuracy alone. On ImageNet-R, the difference between refreshed and unrefreshed memory increases from 5.37 points at Task 1 to 14.80 points at Task 4. This growing difference is consistent with the accumulation of representation drift over consecutive tasks. The average DMFB accuracy is 84.32 compared with 78.65 without refresh, while the full learner achieves 87.08. On CIFAR-100, the average DMFB accuracies are 92.00 and 89.78 with and without refresh, respectively. These results show that the benefit of updating memory is also visible when the original classifier is removed. DMFB should nevertheless be interpreted as a test of linear discrimination with the frozen learned backbone, not as a demonstration that the distilled images alone can train an entire network from scratch. Together with replay substitution, this evaluation distinguishes two uses of the memory: guiding updates in existing rehearsal systems and recovering a discriminative classifier when the original head is discarded.

\begin{table}[!ht]
\centering

{\footnotesize
\setlength{\tabcolsep}{2pt}

\begin{tabular}{@{}lrrr@{\quad}rrr@{}}
\toprule
\multirow{2}{*}{Stage}
& \multicolumn{3}{c}{ImageNet-R}
& \multicolumn{3}{c}{CIFAR-100} \\
\cmidrule(lr){2-4}\cmidrule(lr){5-7}
& Full & DMFB & w/o Upd.
& Full & DMFB & w/o Upd. \\
\midrule
Task 0 & 93.57 & 92.05 & 92.05 & 98.25 & 97.90 & 96.90 \\
Task 1 & 88.79 & 86.27 & 80.90 & 96.50 & 94.08 & 93.00 \\
Task 2 & 85.95 & 83.02 & 80.55 & 95.02 & 92.47 & 89.48 \\
Task 3 & 84.44 & 81.35 & 75.64 & 93.30 & 86.67 & 86.40 \\
Task 4 & 82.65 & 78.93 & 64.13 & 92.62 & 88.88 & 83.10 \\
\midrule
Average & 87.08 & 84.32 & 78.65 & 95.14 & 92.00 & 89.78 \\
\bottomrule
\end{tabular}
}
\caption{DMFB under the 5-task protocol. The probe uses only retained distilled memory; w/o Upd. disables historical image refresh.}
\label{tab:dmfb}
\end{table}

\section{Conclusion}
Existing replay strategies face a fundamental trade-off: raw exemplars preserve rich image-level supervision but require sizable memory, whereas compact summaries may omit information useful for continual backbone adaptation. Motivated by this trade-off, we formulate CIL as continual generation and propose ReGMI, whose core CDDGC mechanism compresses optimization signals from previous tasks into a small set of refreshable images. These images are continually updated as the backbone evolves and jointly support backbone adaptation and classifier retraining. Experiments across multiple benchmarks show that this compact distilled memory outperforms most existing methods.

\clearpage
{\small
\bibliography{references}
}

\clearpage
\onecolumn
\appendix
\setcounter{secnumdepth}{1}
\section{Additional Distilled-Image Visualization}
\label{app:gallery}
\begin{figure}[!h]
    \centering
    \includegraphics[width=0.86\textwidth]{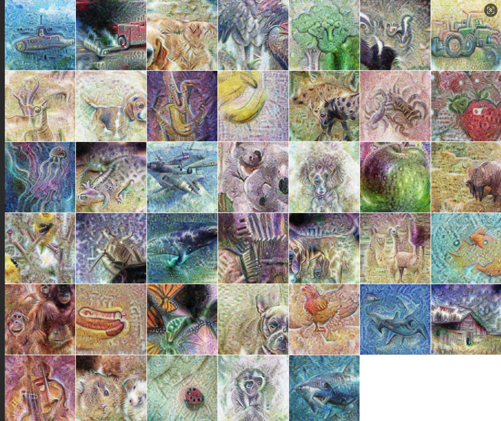}
    \caption{Complete distilled-image gallery for ImageNet-R task 0 under the five-task protocol (one image per class, 40 classes).}
    \label{fig:full-distilled-gallery}
\end{figure}

Figure~\ref{fig:full-distilled-gallery} presents the complete set of 40 distilled images from the initial task of the five-task ImageNet-R protocol. Each image represents a different class, complementing the first six examples shown in the main paper.

\end{document}